\documentclass[sigconf,nonacm,pbalance]{acmart}
\usepackage{booktabs}
\usepackage{tabularx}
\usepackage{booktabs}
\usepackage{multirow}
\usepackage{amsmath}
\usepackage{balance}

\newcommand{\parlabel}[1]{\vspace{0.5em}\noindent\textbf{#1}}
\newcolumntype{Y}{>{\raggedright\arraybackslash}X}
\newcolumntype{R}[1]{>{\raggedright\arraybackslash}p{#1}}

\begin{document}
\title{Understanding the Principles and Techniques of Efficient~LLM~Inference}
\author{Zhenyu Wang}
\affiliation{%
  \department{Department of Computer Science}
  \institution{University of North Carolina at Chapel Hill}
  \city{Chapel Hill}
  \state{North Carolina}
  \country{USA}}
\email{zywang@cs.unc.edu}

\author{Shahriar Nirjon}
\affiliation{%
  \department{Department of Computer Science}
  \institution{University of North Carolina at Chapel Hill}
  \city{Chapel Hill}
  \state{North Carolina}
  \country{USA}}
\email{nirjon@cs.unc.edu}

\begin{abstract}
On the same phone, a language model can process a prompt faster on the GPU and generate subsequent tokens faster on the CPU. On a server, batch size offers a way to balance aggregate throughput and responsiveness for individual users. We analyze how computation and memory traffic shape large language model (LLM) inference on CPUs, GPUs, and heterogeneous systems. Our analysis establishes a handoff threshold below which switching processors between prefill and decoding reduces end-to-end latency. For a fixed output length and a handoff delay that grows linearly with prompt length, we identify the range of prompt lengths that favor switching. We further bound the additional latency due to output length prediction errors and characterize when the selected execution strategy remains optimal. To assess the sensitivity of these decisions to throughput uncertainty, we derive a worst-case handoff threshold under bounded variations. Applying this analysis to published measurements across 20 model--device configurations, we find that 19 have a positive handoff threshold under nominal conditions, with 16 retaining a positive threshold under hypothetical throughput variations of $\pm 5\%$. We connect these analytical insights to inference techniques including weight representation, compute kernels, memory management, speculative decoding, and scheduling. Comparisons within published studies illustrate the role of numerical precision in processor selection, the influence of kernel design on the benefits of key--value (KV) cache compression, and the ability of chunked prefill to balance first-token and inter-token latency.
\end{abstract}


\maketitle
\begingroup
\setlength{\parskip}{0pt plus 0.4pt}
\section{Introduction}
\label{sec:intro}

A large language model (LLM) handles a request in two phases. During \emph{prefill}, it processes the prompt and produces the first output token. During \emph{decoding}, it generates the remaining tokens one at a time. The relative importance of these phases varies across applications. A phone that turns a long sensor log into a short alert may spend most of its time processing the prompt, whereas one that explains the alert to a user may spend more time generating the response. Both applications can use the same model, yet they may favor different processors.

Measurements by Cai et al.\ illustrate why~\cite{npu}. On a Xiaomi 17 running a four-bit Llama-3.2-1B model with llama.cpp, the GPU backend processes the prompt at 744.0 tokens/s and the CPU backend at 326.8 tokens/s. During generation, the ordering reverses, with the CPU delivering 76.1 tokens/s and the GPU 46.1 tokens/s. These measurements suggest processing the prompt on the GPU and generating the response on the CPU. The system must then make the key--value (KV) cache computed by the GPU available to the CPU in a compatible layout. Whether the split pays off depends on the cost of this handoff and the time saved in each phase, which in turn depend on the lengths of the prompt and the response.

The choice becomes more complicated when a system serves multiple requests concurrently. During prefill, a worker can reuse each weight it loads across many input positions. During decoding, a worker generating one token per request can reuse the weights across requests in the same batch. A larger batch can therefore improve GPU utilization while increasing the memory required to store the KV histories of individual requests~\cite{unveiled,paged,qserve}. On a CPU server, distributing threads across nonuniform memory access (NUMA) nodes can introduce costly remote memory accesses when computation and data placement are poorly aligned~\cite{arclight}. As in the mobile example, a service can also assign the two phases to separate workers, gaining flexibility in resource allocation at the cost of transferring KV state between them~\cite{splitwise,distserve}.

\begin{table*}[t]
  \caption{Four families of inference techniques with representative CPU and GPU implementations. The last column identifies the comparison of interest for each family.}
  \label{tab:map}
  \begin{tabularx}{\textwidth}{@{}R{.22\textwidth}YYY@{}}
    \toprule
    Family & CPU examples & GPU examples & Comparison \\
    \midrule
    Weights and kernels (\S\ref{sec:weights}) & Packed dot products and lookup tables of signed activation sums~\cite{armcode,tmac} & Tiled matrix multiplication with fused weight conversion~\cite{marlin,qserve} & At fixed weight precision and layout, compare time per row as more rows reuse each tile. \\[2pt]
    Context and memory (\S\ref{sec:context}) & Cache-resident weights and attention scoring with compressed keys~\cite{llcache,nomad} & Tiled attention, paged KV allocation and prefix sharing~\cite{flashatt,paged,sglang} & Fix context length and memory budget. Compare KV size, bytes read per query and maximum concurrency. \\[2pt]
    Speculative decoding (\S\ref{sec:decoding}) & Draft generation and KV cache rollback after rejection~\cite{speccpu} & Parallel verification of candidate sequences or token trees~\cite{specinfer,magicdec} & Compare total time per committed token at the same output fidelity. \\[2pt]
    Placement and scheduling (\S\ref{sec:placement}) & NUMA-aware placement and phase-specific core allocation~\cite{arclight,sandwich} & Continuous batching, chunked prefill and phase separation~\cite{orca,sarathi,distserve} & For the same request trace, compare queueing, synchronization and transfer delays. \\
    \bottomrule

  \end{tabularx}
\end{table*}

These examples illustrate a broader challenge in evaluating LLM inference. The benefits of an inference optimization depend on the processor, workload, and performance metric. Three questions help interpret the gains.

First, \emph{which phase improves?} Gope et al.\ report that a packed kernel on an Arm server nearly triples prefill throughput for Llama-3 8B at a batch size of one but improves decoding throughput by less than two percent. At a batch size of 32, the same kernel more than doubles decoding throughput~\cite{armcode}. Second, \emph{which part of the system benefits?} QServe illustrates how a kernel optimized for a four-bit KV cache can reduce both memory use and attention latency during decoding~\cite{qserve}. Third, \emph{who sees the gain?} A service can complete more requests per second by admitting larger batches even as individual requests take longer. Reporting the time to the first token and the intervals between subsequent tokens complements aggregate throughput with a measure of the delays users experience~\cite{sarathi}.

Previous studies have examined efficient LLM inference from complementary perspectives. Zhou et al.\ investigate inference optimizations at the data, model, and system levels~\cite{survey}. Yuan et al.\ use the roofline model to relate inference algorithms to hardware resources~\cite{unveiled}. Chen et al.\ examine compression and system optimization for on-device models~\cite{edgesurvey}. Other studies focus on storage and memory bottlenecks during inference~\cite{iosurvey} or the design of speculative decoders~\cite{specsurvey}.

We investigate how the effectiveness of inference optimizations varies across processors, workloads, and deployment settings. Our analysis focuses on the computational requirements and memory access patterns of prefill and decoding on CPUs and GPUs. When different processors favor different phases, we derive a handoff threshold below which heterogeneous execution achieves lower latency than both CPU-only and GPU-only execution under our model. For a fixed output length and a linearly increasing handoff delay, we identify the prompt lengths that favor switching. Since the output length is generally unknown when the execution strategy is selected, we bound the additional latency due to prediction errors and establish a sufficient condition under which the selected strategy remains optimal. We also derive a worst-case handoff threshold under bounded throughput variations and apply it to published measurements across five language models and four mobile devices.

We extend our discussion to weight representation and compute kernels, context and memory management, speculative decoding, and placement and scheduling, with particular attention to how phase throughput and KV cache transfer costs influence processor selection. We compare measurements within individual studies to preserve their original workloads and baselines and discuss how deployment conditions may influence the reported benefits. Table~\ref{tab:map} presents representative CPU and GPU implementations and the comparison of interest for each technique.

The effectiveness of these techniques often depends on how they are combined. Compressing the weights can leave the KV cache as the dominant source of memory traffic during decoding~\cite{iosurvey}. By verifying several candidate tokens in one pass, speculative decoding allows the target model to reuse weights across token positions, much as it does during prefill~\cite{magicdec,iosurvey}. A scheduler can use the memory saved by quantization to accommodate more concurrent requests or to retain shared prompt prefixes. The former increases the opportunity for weight reuse across requests~\cite{paged}, while the latter avoids repeated prompt computation~\cite{sglang}. Which allocation better meets a given latency objective depends on the workload.

Section~\ref{sec:background} establishes the analytical foundations of LLM inference and examines how computation, data movement, and processor selection affect request latency. Sections~\ref{sec:weights}--\ref{sec:placement} examine inference optimizations across platforms ranging from phones and single-board computers to servers with multiple CPU sockets or GPUs. Section~\ref{sec:evidence} examines the trade-offs among latency, throughput, and energy efficiency and discusses the comparability of evaluation methods. Section~\ref{sec:directions} outlines open research questions.

\section{Analytical Foundations}
\label{sec:background}

We focus on inference with decoder-only autoregressive language models on CPUs, integrated and discrete GPUs, and heterogeneous systems that combine them. We also consider mobile neural processing units (NPUs) where they influence the placement of inference workloads.

To understand why the relative performance of CPUs and GPUs varies across workloads, we first examine the two phases of LLM inference and their contributions to request latency. We then discuss how computational requirements, memory bandwidth, and data reuse affect each phase and under what conditions dividing inference between processors can reduce overall latency.

\subsection{Prefill, decoding, and latency}
A decoder-only Transformer consists of a stack of layers, each containing a self-attention module and a feed-forward network~\cite{survey}. During \emph{prefill}, the model processes the known prompt positions in parallel under a causal mask~\cite{unveiled,llama} and predicts the first output token~\cite{paged}. During ordinary \emph{decoding}, the model processes one token at a time to predict the next, reusing the keys and values cached from earlier positions~\cite{mqa}. Prefill accounts for most of the inference time for a request with a long prompt and a one-token answer, whereas decoding may dominate for a request with a long continuation.

Let $P$ be the prompt length and $G\geq 1$ the number of output tokens. We measure end-to-end request latency from the time the client submits a request until it receives the last output token. Let $T_{\rm first}$ denote the time to first token (TTFT) and $\Delta_i$ the inter-token latency (ITL) between the arrival of output tokens $i-1$ and $i$. Then
\begin{equation}
  T_{\rm request}=T_{\rm first}+\sum_{i=2}^{G}\Delta_i .
  \label{eq:lat}
\end{equation}
This definition accounts for queueing, model loading, tokenization, and communication delays whenever they contribute to the measured latency. For example, generating 20 output tokens with a TTFT of 600\,ms and an average ITL of 50\,ms takes 1.55\,s. Halving the TTFT saves 300\,ms, whereas halving the average ITL saves 475\,ms. For a single output token, the summation term vanishes. In a shared service, processing newly arriving prompts can also delay the generation of subsequent tokens for ongoing requests~\cite{sarathi}.

\subsection{Compute, bandwidth, and working set}

\parlabel{Roofline analysis.}
The roofline model relates the execution time of a kernel to its computational requirements and memory traffic~\cite{roofline,unveiled}. For a kernel $j$, the execution time is bounded below by
\begin{equation}
  t_j \geq \max\!\left(F_j/\Pi_j,\;D_j/\beta_j\right),
  \label{eq:roof}
\end{equation}
where $F_j$ denotes the number of operations, $D_j$ the number of bytes transferred across a specified memory boundary, and $\Pi_j$ and $\beta_j$ the corresponding upper bounds on computational throughput and memory bandwidth.

The amount of data transferred depends on how effectively a kernel reuses data across the memory hierarchy. A \emph{tile} is a block of a matrix that a kernel processes as a unit. On a CPU, retaining a tile in the last-level cache avoids repeated reads from DRAM~\cite{cake}. On a GPU, reusing tiles in on-chip memory can similarly reduce accesses to device memory~\cite{flashatt}.

Computational throughput also depends on the operations and data types supported by the hardware. For example, in addition to matrix multiplications performed by Tensor Cores, quantized GPU kernels may incur overhead from unpacking weights, applying quantization scales, and reducing partial sums~\cite{qserve}. On CPUs, the performance of lookup-based kernels similarly depends on the throughput of vector instructions used for table lookups and aggregation~\cite{tmac}. When computational throughput and memory bandwidth are estimated through benchmarking, Eq.~\eqref{eq:roof} provides a performance estimate unless the measured rates are guaranteed upper bounds.

\parlabel{Weight reuse and arithmetic intensity.}
Consider a dense projection that applies $N_a$ weights to each of $m$ input rows. Counting multiplications and additions separately, the projection requires approximately $2mN_a$ operations. If each $b_w$-bit weight is fetched once and reused across all $m$ rows, the number of operations per weight byte is approximately
\begin{equation}
  I_{\rm w} \approx \frac{2mN_a}{N_a b_w/8} = \frac{16m}{b_w}.
  \label{eq:intensity}
\end{equation}
With four-bit weights, this corresponds to four operations per weight byte for a single row and 128 for 32 rows. These rows may correspond to prompt tokens during prefill, tokens from different sequences during batched decoding, or candidate tokens during speculative verification~\cite{armcode,qserve,magicdec}. Although these cases differ in their attention patterns and scheduling requirements, they all provide opportunities for weight reuse.

Eq.~\eqref{eq:intensity} considers only weight traffic. A comparison with the hardware's compute-to-bandwidth ratio must also account for input activations, outputs, quantization metadata, and repeated memory accesses at the same memory boundary. During decoding, increasing the batch size allows more sequences to share the cost of loading weights~\cite{magicdec}, but generally increases the memory required for the KV cache~\cite{paged}.

\parlabel{KV cache growth and memory footprint.}
For dense attention with $L$ layers, $B$ independent sequences of cached length $S$, $H_{\rm kv}$ KV heads per layer, head width $d_h$, and $b_{\rm kv}$ bits per cached element, the logical KV cache size in bytes is~\cite{iosurvey}
\begin{equation}
  M_{\rm KV}=2 L B S H_{\rm kv} d_h b_{\rm kv}/8.
  \label{eq:kv}
\end{equation}
The factor of two accounts for keys and values. For sequences of unequal length, $BS$ is replaced by $\sum_{i=1}^{B} S_i$. Multi-query and grouped-query attention can reduce the number of KV heads while preserving the number of query heads~\cite{mqa,gqa}.

The physical memory footprint can differ from this logical size. Sharing KV blocks across requests can reduce memory consumption, whereas partially filled blocks leave some allocated space unused~\cite{paged}. Quantization scales and zero-points~\cite{kivi} and replication of KV heads across devices~\cite{gqa} can introduce additional storage overhead.

For a single sequence with 28 layers, eight KV heads, a head width of 128, and an FP16 KV cache, Eq.~\eqref{eq:kv} gives 1.75\,GiB at 16,384 positions. By comparison, three billion four-bit weights occupy approximately 1.40\,GiB before accounting for quantization metadata. For a dense model with a single copy of $N_a$ weights, the two payloads are equal at a per-sequence length of
\begin{equation}
  S^{\star}_B=\frac{N_a b_w} {2 L B H_{\rm kv}d_h b_{\rm kv}} .
  \label{eq:payload}
\end{equation}
In this example, the crossover occurs at approximately 13,100 positions for a single sequence and 3,300 positions per sequence for a batch of four. Halving the weight bit width halves the crossover length, whereas halving the KV bit width doubles it.

This crossover describes storage requirements. Two kernels with the same logical KV cache size can generate different amounts of memory traffic. For example, one kernel may reuse cached keys and values across query heads directly, while another explicitly replicates them in a temporary buffer.

\subsection{When does switching processors reduce latency?}
\label{sec:handoff}

The processor that achieves higher throughput during prefill may differ from the one that achieves higher throughput during decoding. In such cases, assigning each phase to its faster processor can reduce request latency, provided that the time saved outweighs the overhead of switching between processors. Yun et al.\ study processor selection using execution profiles and energy--delay preferences~\cite{yun_dispatch}. Here we focus on completion latency.

\parlabel{Execution time and handoff threshold.}
Let $p_x$ and $d_x$ denote the prefill and decoding throughput of backend $x$, respectively, where $x=c$ for the CPU and $x=g$ for the GPU. For an isolated request with constant throughput, we approximate the prefill time by $P/p_x$ and each inter-token interval by $1/d_x$. The estimated execution time on a single backend is therefore $T_x=P/p_x+(G-1)/d_x$.

Consider a system in which the GPU processes the prompt and the CPU generates the subsequent tokens. The estimated execution time is
\begin{equation}
  T_{g\to c}=P/p_g+H+(G-1)/d_c ,
  \label{eq:split}
\end{equation}
where $H$ denotes the additional delay on the critical path due to synchronization, KV cache transfer and conversion, and preparation of the second backend.

Assume that all three execution strategies incur the same fixed costs apart from the handoff and that switching processors preserves the throughput of each phase. Under these assumptions, the hybrid strategy outperforms both single-backend alternatives if and only if
\begin{equation}
  H < \min\!\left\{ P\!\left(\frac{1}{p_c}-\frac{1}{p_g}\right), (G-1)\!\left(\frac{1}{d_g}-\frac{1}{d_c}\right) \right\}.
  \label{eq:handoff}
\end{equation}
The first term represents the time saved by performing prefill on the GPU instead of the CPU, and the second represents the time saved by performing decoding on the CPU instead of the GPU. The smaller of these two savings determines the threshold below which switching processors reduces request latency relative to both alternatives.

\parlabel{Example and practical considerations.}
For example, suppose that the CPU and GPU achieve prefill throughput of 400 and 800 tokens/s, respectively, and decoding throughput of 100 and 50 tokens/s, respectively. For a prompt of 256 tokens, performing prefill on the GPU saves 320\,ms. During decoding, the CPU saves 10\,ms per subsequent token. For a 16-token answer, the total decoding saving is 150\,ms, so switching processors reduces latency relative to both alternatives only if the handoff takes less than 150\,ms.

The decoding saving increases linearly with the number of output tokens and equals the prefill saving at 33 output tokens. For longer answers, the prefill saving becomes the limiting factor, and the handoff threshold remains at 320\,ms. For a single output token, there is no decoding work to transfer.

\parlabel{Sensitivity to output length prediction.}
The output length is generally unknown when the execution strategy is selected. For a fixed prompt, assume that the phase throughputs and handoff delay $H$ remain constant as the output length varies. Let $T_k(G)$ denote the execution time of strategy $k$ for $G$ output tokens. Among the three strategies above, let $i$ and $j$ denote the strategies that minimize execution time for the predicted length $\hat{G}$ and the actual length $G$, respectively. The additional latency due to prediction error satisfies
\begin{equation}
  \label{eq:new}
  0 \leq T_i(G)-T_j(G) \leq |G-\hat{G}| \left|\frac{1}{d_c}-\frac{1}{d_g}\right|.
\end{equation}
This follows from $T_i(\hat{G})\leq T_j(\hat{G})$ and the fact that each execution strategy has a slope of either $1/d_c$ or $1/d_g$ with respect to output length. The bound separates the effect of prediction accuracy from the difference in per-token decoding time between processors. For the same prediction error, a larger difference in decoding time increases the potential latency penalty. Conversely, processors with similar decoding throughput can tolerate larger prediction errors under the same latency budget.

An error in output length prediction does not necessarily incur an additional latency penalty. For example, CPU-only execution and heterogeneous execution with GPU prefill and CPU decoding share the same per-token decoding time. Their relative ordering is therefore independent of the output length. More generally, if the prediction error is bounded by $\epsilon$ tokens, the selected strategy remains optimal whenever its predicted latency advantage over the fastest alternative using a different decoding processor exceeds $\epsilon|1/d_c-1/d_g|$. This condition provides a way to determine how much prediction error a placement decision can tolerate.

\parlabel{Sensitivity to throughput uncertainty.}
Phase throughputs may also vary across operating conditions. Yun et al.\ investigate the effects of execution profile errors on processor selection~\cite{yun_dispatch}. We consider the handoff threshold under bounded throughput uncertainty. Suppose that each nominal throughput $r\in\{p_c,p_g,d_c,d_g\}$ can independently vary within $[r(1-\eta),r(1+\eta)]$, where $0\leq\eta<1$. Let $r^\pm=r(1\pm\eta)$. The smallest handoff threshold over these throughput ranges is
\begin{equation}
  \label{eq:robust}
  \begin{aligned}
    H_\eta=\min\Bigg\{& P\left(\frac{1}{p_c^+}-\frac{1}{p_g^-}\right), (G-1)\left(\frac{1}{d_g^+}-\frac{1}{d_c^-}\right) \Bigg\}.
  \end{aligned}
\end{equation}
This follows from the monotonicity of the two terms in Eq.~\eqref{eq:handoff} with respect to the corresponding throughputs. For a fixed handoff delay $H$, heterogeneous execution outperforms both single-backend alternatives throughout these ranges if and only if $H<H_\eta$.

In practice, phase throughput can vary with context length, and the handoff cost depends on how processors share memory and represent the KV cache. In a shared service, queueing delays and opportunities to overlap computation across requests can further affect the relative performance of the three strategies.

\section{Weight representation and compute kernels}
\label{sec:weights}

Four-bit weights can be used in integer dot products on CPUs~\cite{armcode}, floating-point matrix multiplications on GPUs~\cite{marlin}, or lookup-based computations on either processor~\cite{tmac,lutgemm}. The quantization method determines how the original weights are approximated, while the compute kernel determines how the resulting representation is used during inference. We consider these two aspects together because a compact weight representation can still require substantial temporary storage if the kernel reconstructs the entire weight matrix before multiplication~\cite{flute}.

\subsection{Post-training quantization}

In groupwise quantization, $g$ weights share a scale and, in some formats, a zero point. With $b$ bits per weight index and $r$ bits of metadata per group, the effective storage requirement for a full group is $b_{\rm eff}=b+r/g$ bits per weight before padding. The Q4\_0 format described by Gope et al., for example, stores a 16-bit scale alongside 32 four-bit weights, giving an effective width of 4.5 bits per weight~\cite{armcode}. Substituting $b_{\rm eff}=4.5$ for $b_w$ in Eq.~\eqref{eq:intensity} accounts for the additional traffic from fetching each scale once per group. Relative to FP16, this layout reduces the weight storage requirement by a factor of $16/4.5\approx3.56$, although the computational overhead of applying the scales depends on the kernel.

\parlabel{Managing quantization error.}
The effect of weight quantization on a layer's output depends on its input activations. GPTQ uses approximate second-order information to compensate for quantization errors by updating the remaining weights as successive columns are quantized~\cite{gptq}. AWQ uses observed activations to select per-channel scaling factors that protect salient weights~\cite{awq}. Both approaches support low-bit weights with higher-precision activations.

Efficient integer matrix multiplication instructions provide a further incentive to quantize activations. SmoothQuant transfers part of the quantization difficulty from activations to weights through a per-channel rescaling that preserves the original matrix product before quantization~\cite{smooth}. LLM.int8() instead isolates outlier feature dimensions and computes their contributions in FP16, while processing the remaining dimensions in INT8 and combining the two results~\cite{llmint8}.

\parlabel{Quantization granularity and channel ordering.}
Another design choice concerns which values share quantization parameters. ZeroQuant combines groupwise weight quantization and token-wise activation quantization with an optimized inference backend~\cite{zeroquant}. RPTQ reorders activation channels to group those with similar numerical ranges~\cite{rptq}. Outlier Suppression+ uses channel-wise shifting and scaling~\cite{outlier}, while OmniQuant learns weight clipping and equivalent transformation parameters during calibration~\cite{omni}.

The implementation of these transformations also affects their runtime cost. Explicitly reordering activation channels during inference introduces additional data movement and can require temporary storage. RPTQ reduces this overhead by reordering weights before deployment and fusing activation reordering into layer normalization~\cite{rptq}.

\parlabel{Weight codes.}
SpQR and the dense-and-sparse variant of Squeeze-LLM retain selected weights at higher precision in a separate sparse matrix, allowing the remaining weights to be processed using dense low-bit kernels~\cite{spqr,squeezellm}. This representation introduces additional storage for sparse indices and computation for processing the retained weights. QuIP and QuIP\# apply orthogonal transformations before quantization to reduce the concentration of large weight values~\cite{quip,quips}. QuIP\# additionally uses codebooks based on the $E_8$ lattice~\cite{quips}. GPTVQ represents groups of weights using vector quantization~\cite{gptvq}, while QTIP employs trellis-coded quantization~\cite{qtip}. AQLM approximates each group of weights by a sum of vectors selected from multiple learned codebooks~\cite{aqlm}.

For example, a single 16-bit index can select among 65,536 vectors. Alternatively, two eight-bit indices can encode the same number of ordered pairs using two codebooks with only 256 entries each. The additive representation requires an additional summation and restricts the set of representable vectors, but smaller codebooks can improve GPU cache utilization~\cite{aqlm}.

\parlabel{Microscaling floating-point formats.}
The precision of the shared scale can itself affect quantization error. MXFP4 and NVFP4 both represent individual elements using four bits. MXFP4 shares an eight-bit power-of-two scale (E8M0) across 32 elements, whereas NVFP4 uses an eight-bit floating-point scale (E4M3) for every 16 elements and an additional FP32 scale for the entire tensor~\cite{mrgptq}. The block scales alone add 0.25 and 0.5 bits per element, respectively.

The choice of format also affects the effectiveness of outlier mitigation. QuaRot uses randomized Hadamard rotations~\cite{quarot}, while SpinQuant learns rotation matrices to reduce the influence of outliers in weights and activations~\cite{spinquant}. Egiazarian et al.\ show that the benefits of rotation depend on the block size and scale precision of the quantization format. For Llama-3.1-8B-Instruct with round-to-nearest quantization, adding Hadamard rotations improves average accuracy with MXFP4 but reduces it with NVFP4~\cite{mrgptq}.

Their MR-GPTQ method applies blockwise Hadamard rotations to weights and activations. The GPU implementation incorporates weight rotations offline and fuses activation rotations with quantization and scale computation during inference~\cite{mrgptq}. This separates the one-time cost of preparing the weights from the recurring cost of transforming activations.

\subsection{Sparsity}

SparseGPT and Wanda select individual weights for removal~\cite{sparsegpt,wanda}. Whether pruning reduces computation or memory traffic depends on the sparsity pattern and the kernel used to process the remaining weights. SparAMX stores nonzero weights together with a bitmap and reconstructs dense weight tiles for Intel Advanced Matrix Extensions (AMX)~\cite{spar}. On NVIDIA Ampere GPUs, Sparse-MARLIN exploits hardware-supported 2:4 sparsity, which retains two weights in each group of four consecutive weights~\cite{marlin}. SparAMX incurs additional instructions to reconstruct weight tiles, whereas Sparse-MARLIN imposes constraints on which weights can be pruned and requires metadata to identify the retained positions. The fraction of zero weights alone therefore does not determine the performance gain.

With activation sparsity, the weights needed during decoding can vary from token to token. PowerInfer distributes neurons across CPU cores, each of which processes only the neurons predicted to be active~\cite{powerinfer}. On GPUs, DejaVu stores the second weight matrix of each feed-forward block in column-major order so that the weights associated with each selected neuron are contiguous in memory. When multiple tokens share a weight scan, the kernel must access the union of their selected columns. Larger batches can therefore reduce the fraction of weights that can be skipped~\cite{dejavu}.

\subsection{Packed arithmetic on CPUs and GPUs}

A dense projection for a single token can be expressed as a matrix--vector product (GEMV). Processing multiple prompt positions or concurrent requests together turns the projection into a matrix--matrix product (GEMM)~\cite{armcode}. A GEMM kernel can reuse each group of weights across multiple input rows, amortizing the cost of loading and unpacking the weights and improving the utilization of matrix instructions. As the batch size increases, the computation can transition from being memory-bound to compute-bound~\cite{qserve}.

\parlabel{CPU vector and matrix instructions.}
FBGEMM fuses quantization operations with matrix multiplication and generates kernels tailored to specific matrix shapes~\cite{fbgemm}. QIGen generates kernels for quantized language models based on hardware characteristics, such as cache size, and quantization constraints, such as weight grouping~\cite{qigen}. Shen et al.\ combine an INT4 quantization pipeline with a CPU runtime supporting vector instructions and Intel AMX~\cite{intelcpu}.

On Arm CPUs, Gope et al.\ interleave packed weights from multiple output channels to improve the reuse of input activations in GEMV. Their GEMM kernels additionally amortize the cost of loading and unpacking weights across multiple input rows. This reordering preserves the storage requirement per weight. However, processing more input rows and output channels simultaneously requires additional registers to hold partial sums, limiting the number of rows and channels that the kernel can process together~\cite{armcode}.

\parlabel{GPU work partitioning.}
In a GPU matrix multiplication, thread blocks can compute disjoint tiles of the output matrix. When the number of input rows is small, the output may contain too few tiles to fully utilize the available streaming multiprocessors. Partitioning the computation along the inner dimension increases parallelism but requires a subsequent reduction of partial results. MARLIN assigns stripes of weight tiles to streaming multiprocessors to balance the workload while limiting the number of reductions. It also overlaps asynchronous memory loads with weight unpacking and computation, converting INT4 weights to FP16 for Tensor Core operations~\cite{marlin}.

Activation precision also influences the choice of matrix instructions. QServe uses four-bit weights, eight-bit activations, and a four-bit KV cache. It reorders weights before inference and unpacks them into eight-bit operands during execution for INT8 Tensor Core operations~\cite{qserve}. Quant-LLM addresses the memory alignment challenges of six-bit floating-point weights by rearranging their bits offline and reconstructing FP16 operands in registers during inference~\cite{quantllm}. In both designs, the packed representation determines the storage requirement for the weights, while the expanded representation determines which matrix instructions can process them. Fusing weight conversion with matrix multiplication avoids writing the reconstructed weight matrix to device memory and subsequently reading it back~\cite{flute}.

\subsection{Table lookup and portability}

Lookup tables serve two distinct purposes in low-bit inference. They can store partial dot products computed from the current input or reconstruct weight values from quantization indices. This distinction determines when a table can be constructed and how its entries can be reused.

\parlabel{Reusing partial dot products.}
T-MAC on CPUs and LUT-GEMM on GPUs precompute partial dot products between groups of input activations and possible binary weight patterns~\cite{tmac,lutgemm}. The resulting tables can be reused across output channels, with each weight pattern serving as a lookup index. Larger groups reduce the number of lookups required but increase the number of possible patterns exponentially. Bitnet.cpp specializes lookup-based computation for ternary weights through element-wise lookup tables~\cite{bitcpp}.

The efficiency of these methods also depends on how table entries are accessed and partial results are accumulated. Vec-LUT stores partial dot products for multiple tokens contiguously, allowing a single lookup to retrieve a vector of results~\cite{vlut}. RegLUT reduces memory traffic by retaining partial sums in vector registers~\cite{reglut}. On GPUs, limited shared-memory bandwidth can diminish the performance gains of lookup-based computation as the batch size increases~\cite{lutgemm}.

\parlabel{Reconstructing quantized weights.}
When a lookup table maps quantization indices to weight values, its contents are independent of the input and can be prepared before inference. FLUTE combines offline weight reordering with vectorized table lookups and table replication to reduce memory access instructions and shared-memory bank conflicts on GPUs~\cite{flute}.

Codebook design also affects execution efficiency. AQLM supports additive quantization on both CPUs and GPUs. Its GPU experiments show that multiple smaller codebooks can increase generation throughput while keeping the number of index bits per weight unchanged. The authors attribute this improvement to more efficient GPU cache utilization~\cite{aqlm}.

\parlabel{Kernel selection and portability.}
The effectiveness of a quantized representation depends on the instructions available on the target processor and the matrix shapes encountered during inference. TVM and Ansor explore execution schedules for tensor programs across hardware targets~\cite{tvm,ansor}. V-Seek optimizes quantized matrix operations for a many-core RISC-V processor~\cite{vseek}. A study on the same processor shows that the benefits of vectorization depend on matrix shape and arithmetic intensity~\cite{rvv}. Georganas et al.\ demonstrate how two-bit weight representations can be supported through specialized kernels on both x86 CPUs and Intel Xe2 GPUs~\cite{aiPC}.

\parlabel{Faster GPU prefill.}
For the split in Section~\ref{sec:handoff}, let $\delta_p=1/p_c-1/p_g>0$ be the GPU prefill saving per token and $D=(G-1)(1/d_g-1/d_c)>0$ the total CPU decoding saving. For a fixed request, increasing only $p_g$ raises the threshold in Eq.~\eqref{eq:handoff} when $P\delta_p<D$. Otherwise, GPU-only and hybrid execution benefit equally and the threshold stays at $D$.

\section{Context and memory management}
\label{sec:context}

Consider an assistant that answers successive questions about a sensor log. When the assistant processes the log for the first time, the amount of temporary storage depends on how many attention scores the implementation retains at once. During generation, each new query accesses the growing KV cache, increasing memory traffic as the context grows. Retaining the KV cache between requests can also avoid repeated computation when follow-up questions share the same prompt prefix.

\subsection{Dense attention across phases}

\parlabel{Prompt processing.}
A straightforward implementation of dense attention writes a matrix of query--key scores, applies a row-wise softmax, and multiplies the resulting probabilities by the values. For a prompt of length $P$, a standard causal mask leaves $P(P+1)/2$ valid score entries per head. The scores can be discarded once their contribution to the output is known, whereas the keys and values of Eq.~\eqref{eq:kv} remain useful during generation.

Two implementations illustrate how tile shape affects temporary storage and computational efficiency. In SlimAttention, He et al.\ assign each CPU worker a strip of scores that spans the softmax dimension and reuse the buffer for successive strips~\cite{cpuopt}. The worker can normalize a full row at a time, but its buffer grows with the history. FlashAttention tiles both dimensions of the score matrix so that individual score tiles can be computed and processed in on-chip memory on a GPU~\cite{flashatt}. It updates the softmax statistics and the attention output incrementally, avoiding the need to materialize the full score matrix in device memory.

Successive versions of FlashAttention address different performance bottlenecks in tiled attention. FlashAttention-2 distributes work within a head across thread blocks and reduces communication between warps~\cite{flashatt2}. FlashAttention-3 exploits asynchronous operations on Hopper GPUs to overlap data movement, matrix multiplication, and softmax computation~\cite{flashatt3}. On Blackwell GPUs, FlashAttention-4 identifies exponential evaluation as a potential bottleneck as matrix multiplication throughput increases. It addresses this bottleneck by emulating some exponential evaluations in software and conditionally rescaling the running attention output~\cite{flashatt4}.

\parlabel{Single-token generation.}
During decoding, each query head has only one query row per sequence, so partitioning by rows can leave much of a GPU idle. A long history offers another source of parallelism. Divide the unmasked positions for a query into disjoint nonempty chunks $C$, and let $o_C$ denote the normalized attention output within a chunk and $\ell_C$ the log-sum-exp of its scaled attention scores. Applying the attention composition operator described in FlashInfer~\cite{flashinfer} across the chunks gives
\begin{equation}
  o=\frac{\sum_C \exp(\ell_C)\,o_C} {\sum_C \exp(\ell_C)} .
  \label{eq:attmerge}
\end{equation}
Each chunk therefore contributes one vector and one scalar per query. The weights in Eq.~\eqref{eq:attmerge} restore each chunk's share of the total attention mass, whereas a uniform average would give a weakly attended chunk as much influence as a strongly attended one.

FlashInfer partitions long histories in this way, plans the assignment of work to GPU thread blocks on the CPU, and reuses a plan across compatible layers~\cite{flashinfer}. FlashDecoding++ reduces synchronization during softmax computation by using a common offset across chunks. If a shifted score falls outside a predefined numerical range, the softmax for the affected row is recomputed using a synchronized implementation~\cite{flashdecodepp}.

Partitioning the KV history also enables parallel attention computation on CPUs. NEO distributes blocks of each request's KV cache across CPU threads and combines their partial attention outputs~\cite{neo}. This reduces the amount of data each thread must process at the cost of coordinating threads and aggregating their results.

\subsection{KV representation and access}

\parlabel{Head sharing and precision.}
Multi-query attention shares one KV head among all query heads, whereas grouped-query attention shares one KV head within each group~\cite{mqa,gqa}. Both approaches reduce the number of distinct KV vectors stored relative to conventional multi-head attention. The corresponding reduction in memory traffic depends on how effectively these vectors are reused across query heads. For example, assigning different query heads to separate GPU thread blocks can result in redundant loads of the same KV vectors~\cite{flashinfer}.

In addition to sharing KV heads, reducing the precision of cached vectors can further decrease memory consumption. He et al.\ store the KV cache in INT8 with a separate scale for each token and head and convert operands to FP32 within an AVX-512 kernel~\cite{cpuopt}. NoMAD-Attention compresses keys using product quantization. For each query, the CPU constructs lookup tables of inner products with centroids and uses the key codes to retrieve contributions from SIMD registers~\cite{nomad}. The cost of constructing these tables is amortized across the keys in the attention history. The value vectors are still required to compute the weighted sum.

KIVI quantizes keys per channel and values per token while retaining a high-precision residual region. Its GPU implementation fuses dequantization with matrix multiplication~\cite{kivi}. KVQuant investigates key quantization before rotary position encoding, nonuniform quantization, and separate treatment of outliers~\cite{kvquant}. GEAR mitigates quantization errors through low-rank approximations and sparse corrections~\cite{gear}.

\parlabel{Retention and retrieval.}
While head sharing and quantization reduce the storage required per token, cache eviction reduces the number of token positions retained. StreamingLLM preserves initial attention sinks and a sliding window of recent tokens~\cite{stream}. H$_2$O retains recent tokens and heavy hitters identified through accumulated attention scores~\cite{h2o}. Scissorhands estimates token importance from past attention scores during generation~\cite{scissor}, whereas SnapKV uses an observation window at the end of the prompt to identify important prefix positions before generation~\cite{snapkv}. The required cache capacity can also vary across layers and attention heads. PyramidInfer and PyramidKV retain more KV entries in earlier layers and progressively fewer in deeper layers~\cite{pyramidinfer,pyramidkv}. DuoAttention and RazorAttention maintain full KV histories only for retrieval heads and restrict the histories of other heads~\cite{duo,razor}.

Selective retrieval offers another way to reduce memory traffic while preserving access to earlier positions. QUEST estimates the relevance of KV cache pages to the current query and loads the highest-scoring pages~\cite{quest}. SparQ estimates attention scores using a subset of key dimensions before retrieving complete KV vectors for selected positions~\cite{sparq}. InfLLM organizes earlier KV entries into memory blocks and retrieves relevant blocks using representative tokens~\cite{infllm}.

\subsection{Allocation and cross-request reuse}

\parlabel{Block allocation.}
Since the output length of a request is generally unknown in advance, reserving KV cache space for its maximum possible sequence length can waste memory. PagedAttention addresses this problem by dividing the KV cache into fixed-size blocks that vLLM assigns to requests on demand~\cite{paged}. This limits internal fragmentation to at most one partially filled block per sequence, allowing more requests to fit in memory. Although block table accesses introduce additional kernel overhead, Kwon et al.\ report that vLLM sustains higher request rates than FasterTransformer on workloads derived from ShareGPT~\cite{paged}. Differences in scheduling strategies also contribute to the observed performance gap.

Paged allocation offers less benefit for an isolated sequence whose final length is known in advance. CPU-based inference services can also benefit from paged allocation when serving requests of varying lengths. For example, NEO implements paged attention on CPUs to mitigate KV cache fragmentation~\cite{neo}.

\parlabel{Shared prefixes.}
Requests with a common prompt prefix can share its cached keys and values, reducing memory consumption and avoiding repeated prefill computation. SGLang's RadixAttention uses a radix tree to identify and reuse cached prefixes~\cite{sglang}. ChunkAttention further improves memory locality during decoding by grouping attention computations on shared KV chunks~\cite{chunkatt}.

Reusing cached states becomes more challenging when identical passages appear after different contexts. Prompt Cache assigns consistent positions to reusable prompt modules, although encoding modules independently can affect output quality~\cite{promptcache}. CacheBlend selectively recomputes KV states to account for interactions between cached passages~\cite{cacheblend}.

The benefit of reuse also depends on where cached states reside. CPUs can access states stored in host memory directly, whereas discrete GPUs may require additional data transfers~\cite{promptcache}. CacheGen compresses KV tensors to reduce network transfer time. For sufficiently short contexts, however, recomputing the KV states can yield a lower TTFT than retrieving them~\cite{cachegen}.

\parlabel{Prompt length and KV transfer.}
With $B=1$ and $S=P$, the KV cache in Eq.~\eqref{eq:kv} grows linearly with $P$. For a full transfer at constant bandwidth without overlap, let $H(P)=H_0+\kappa P$, with fixed delay $H_0\geq0$ and transfer time $\kappa>0$ per token. Fix $G$ and the phase throughputs. If $\delta_p\leq\kappa$, transfer consumes the prefill saving. Otherwise, Eq.~\eqref{eq:handoff} gives
\begin{equation}
  \frac{H_0}{\delta_p-\kappa}<P<\frac{D-H_0}{\kappa}.
\end{equation}
This continuous interval is nonempty exactly when $H_0<D(1-\kappa/\delta_p)$.

\subsection{Weight residency and storage I/O}

When model weights exceed the available DRAM capacity, an inference runtime can retain a subset of the weights in memory and retrieve the remaining weights from storage as needed. \emph{LLM in a flash} caches the weights of recently activated neurons and bundles corresponding up-projection and down-projection weights to enable larger flash reads~\cite{flash}. Neuralink places frequently co-activated neurons close together in flash memory and merges nearby read requests to reduce the number of I/O operations~\cite{neuralink}. Both approaches exploit the observation that larger, contiguous reads can achieve higher throughput than small, scattered reads.

Even for a fixed model checkpoint, memory consumption can vary across inference runtimes. In a CPU-only comparison using the same quantized checkpoint, MemVanta exhibits a smaller peak resident set size than llama.cpp but achieves lower token generation throughput~\cite{memvanta}. For systems with discrete GPUs, FlexGen determines how weights, activations, and KV caches are distributed across GPU memory, host memory, and disk. It can also compute attention scores on the CPU when the KV cache resides in host memory, avoiding the cost of transferring the cache to the GPU~\cite{flexgen}. Such decisions connect memory management with workload placement (\S\ref{sec:placement}).

\section{Speculative decoding}
\label{sec:decoding}

A server can apply the same weight matrix to tokens from several independent requests, but an interactive assistant may have only one request ready. Speculative decoding introduces parallelism within a single request. A draft model proposes several future tokens, and the target model scores them in a single forward pass. The verifier may accept only a prefix of the proposed sequence. Whether speculative decoding reduces latency depends on the cost of drafting and verifying the proposals and the number of tokens committed in each iteration~\cite{spec,specsampling,specsurvey}.

\subsection{Verification and output fidelity}

Consider a draft model that proposes a sequence of $k$ tokens. In a single causal forward pass, the target model can score each proposal conditioned on the committed history and the proposals that precede it. In greedy decoding, the verifier accepts the longest prefix that agrees with the target's own successive choices~\cite{blockwise,specsurvey}. At the first mismatch, it emits the target's choice and discards the remaining proposals, whose scores assumed a different history. If all proposals agree, the same pass provides the logits for an additional token~\cite{specsurvey}. Greedy verification reproduces sequential greedy decoding provided that both executions select the same highest-scoring token at each position, including when resolving ties. Differences in numerical precision or reduction order can affect this choice when two logits are close~\cite{specsampling}.

Sampling requires a different verification criterion. For a shared vocabulary, let $q$ denote the distribution from which the proposal $x$ was sampled and $p$ the desired target distribution at the same prefix, accounting for any sampling filters. The standard speculative sampler accepts $x$ with probability $\min(1,p(x)/q(x))$. At the first rejection, it draws a replacement from the normalized positive part of $p-q$~\cite{spec,specsampling}. If all proposals are accepted, the sampler can draw an additional token from the target distribution.

For any token $y$, the probability of proposing and accepting it is $\min(p(y),q(y))$. Accounting for the probability of rejection, resampling contributes the remaining probability mass $\max(0,p(y)-q(y))$. Together, these terms recover the target conditional distribution in exact arithmetic~\cite{spec,specsampling}. This guarantee concerns the output distribution. Two samplers that consume random numbers in different orders can produce different sequences even when initialized with the same random seed~\cite{specsampling}.

\subsection{Verification cost and committed tokens}

\parlabel{Estimating decoding speedup.}
The speedup achieved by speculative decoding depends on the number of tokens committed per round and the cost of drafting and verification. Let $A$ denote the number of committed tokens, including any correction or bonus token, $t_d$ and $t_v$ the drafting and verification times per round, respectively, and $t_t$ the time required by the target model to generate one token through ordinary autoregressive decoding. Following the latency analysis of MagicDec~\cite{magicdec}, the decoding speedup under sequential drafting and verification can be approximated by
\begin{equation}
  S_{\rm spec}\approx \frac{\mathbb{E}[A]\,t_t}{t_d+t_v}.
  \label{eq:spec}
\end{equation}
In practice, scheduling, rejection sampling, and KV cache management can introduce additional overheads~\cite{specillusion,speccpu}. A separate draft prefill can further reduce end-to-end speedup, particularly for short responses~\cite{turbospec}.

\parlabel{Break-even condition.}
Under Eq.~\eqref{eq:spec}, speculative decoding reduces latency when $t_d+t_v<\mathbb{E}[A]t_t$. For a linear draft of $k$ tokens, suppose that each proposal is accepted with probability $a$ given that all preceding proposals have been accepted and that no stopping condition interrupts a round. The expected number of committed tokens is~\cite{spec}
\begin{equation}
  \mathbb{E}[A]=1+\sum_{j=1}^{k}a^j,
  \label{eq:accept}
\end{equation}
where $a^j$ is the probability of accepting the first $j$ proposals. In practice, acceptance probabilities need not be uniform. Liu et al.\ find that acceptance length varies across token positions within a response, across requests, and across datasets~\cite{specillusion}.

\parlabel{Speculation and processor selection.}
Suppose only GPU decoding accelerates by a factor $S_{\rm spec}$ from Eq.~\eqref{eq:spec}, with no additional setup delay. Replacing $d_g$ by $S_{\rm spec}d_g$ in Eq.~\eqref{eq:handoff} gives $D_{\rm spec}=(G-1)(1/(S_{\rm spec}d_g)-1/d_c)$. When $D_{\rm spec}\leq H(P)$, switching offers no latency advantage even if the CPU still decodes faster.

\parlabel{Effect of context length on GPUs.}
For short sequences, large batches can make linear layers compute-bound, increasing the relative cost of speculative verification. As context length increases, KV cache loading can become the dominant cost of decoding. Verification can then amortize this cost across multiple candidate tokens, while the draft model can operate on a smaller KV cache. MagicDec demonstrates that, at a fixed batch size, increasing the context length can turn a slowdown into a speedup even when the expected number of committed tokens per round decreases slightly~\cite{magicdec}.

\parlabel{CPU and heterogeneous execution.}
CPUs can similarly reuse packed weights across candidate positions, although switching between draft and target models can introduce additional overheads. SubTernary caches both computation graphs in a shared memory arena, reuses a persistent thread pool across both phases, and isolates tentative KV entries to enable rollback through a write-pointer reset~\cite{speccpu}. Dovetail distributes execution across processors by running the draft model on a GPU and the target model on a CPU~\cite{dovetail}. This placement allows the larger model to remain in host memory but introduces communication costs when transferring candidate tokens for verification and returning accepted tokens for subsequent drafting rounds.

\subsection{Candidate generation and tree construction}

\parlabel{Sources of candidate tokens.}
Repeated commands or passages from earlier observations can supply candidate tokens without a separate draft model. REST retrieves continuations by matching the current context against a preconstructed datastore~\cite{promptlookup}. Token Recycling stores candidate successors encountered during decoding and uses them to construct a draft tree~\cite{recycle}. Lookahead Decoding generates candidate $n$-grams through parallel Jacobi iterations and verifies previously generated candidates~\cite{lookahead}. Retrieval incurs a search cost even when no match is found~\cite{turbospec}. When a CPU performs retrieval for a GPU verifier, proposal preparation and synchronization can introduce additional latency.

Learned drafting methods differ in the information used to predict future tokens. Medusa adds multiple prediction heads, whereas Hydra conditions each draft head on preceding proposals~\cite{medusa,hydra}. EAGLE predicts the next feature using earlier features and a token sequence shifted one position ahead~\cite{eagle}. EAGLE-2 uses draft confidence to adapt the tree to the current context~\cite{eagle2}, while EAGLE-3 combines features from multiple target layers to predict tokens directly~\cite{eagle3}.

\parlabel{Tree construction and verification.}
Candidate trees allow verification to reuse computation across shared prefixes. For example, the proposals $(u,v,w)$ and $(u,x,y)$ form a tree with five candidate nodes, allowing the verifier to process $u$ only once. SpecInfer uses a topology-aware causal mask to ensure that each node attends only to the committed history, its ancestors, and itself~\cite{specinfer}. Wider trees can cover more alternative continuations. However, increasing the total number of candidate nodes can raise verification costs and temporary KV storage requirements~\cite{specinfer,recycle}.

Sequoia uses dynamic programming to maximize the expected number of generated tokens under a given node budget and an assumed acceptance model~\cite{sequoia}. SpecExec explores large candidate trees on consumer GPUs with target weights offloaded to host memory~\cite{specexec}. Verifying multiple candidates together amortizes host-to-device weight transfers. When weights already reside in GPU memory, verification can still benefit from weight reuse across candidate positions~\cite{magicdec}. On an Apple silicon laptop, Chordiya reports speedups for two of five draft and target configurations and ordinary decoding is faster in the other three at a draft length of four~\cite{specmeasure}.

\parlabel{Sharing a verifier across requests.}
A service must balance parallelism across requests with speculation within each request. In a batched round of duration $d$ in which sequence $i$ commits $A_i$ tokens, the aggregate generation rate is $\sum_i A_i/d$. A request for which no draft token is accepted may receive only one correction token after waiting for the entire round. TurboSpec combines offline profiling with online feedback to adjust proposal and verification lengths as the workload changes. Its objective, termed \emph{goodput}, measures the number of tokens committed to the final output per unit time~\cite{turbospec}.

\section{Placement and scheduling}
\label{sec:placement}

Placement determines where model parameters are stored and inference operations are executed, while scheduling determines when and how requests are processed together. These decisions interact because batch size influences the relative cost of transferring weights and activations between processors~\cite{flexgen,flexinfer,fiddler}.

\subsection{Mobile systems and accelerator partitioning}

\parlabel{Shared memory and data layout.}
An integrated GPU and a CPU can share physical DRAM, but exchanging intermediate results may still require synchronization or data layout conversion. Concurrent execution can also introduce contention for shared memory bandwidth. MNN-LLM adapts weight and activation layouts to the execution characteristics of mobile CPUs and GPUs~\cite{mnnllm}. HeteroInfer uses shared memory and explicit synchronization to coordinate GPU and NPU execution~\cite{heterosoc}. Operator placement and the representation of intermediate results are therefore closely related decisions.

\parlabel{Phase-specific processor selection.}
During single-token decoding, limited parallelism can make kernel dispatch overhead significant. On an iPhone 15 Pro, Zhang and Huang report higher decoding throughput for Llama-3.2-1B in F16 with two CPU threads than with GPU acceleration~\cite{iphone}. Longer prompts provide more opportunities for parallel execution. The llm.npu system divides prompts into fixed-size chunks and assigns selected operations to the CPU or GPU alongside NPU execution~\cite{llmnpu}.

The relative performance of processors across inference phases also depends on the hardware and software configuration. Cai et al.\ identify configurations in which the NPU achieves the highest prefill throughput and the CPU the highest decoding throughput~\cite{npu}. 	In their llama.cpp-based pipeline, Li et al.\ report faster prefill with CPU-only execution and faster decoding with NPU offloading~\cite{stage}.

\parlabel{Memory residency and device constraints.}
Placement decisions can also affect latency across requests. When a phone switches applications, the time required to resume a conversation depends on which model parameters and KV entries remain in memory. LLMS compresses and swaps KV cache chunks and overlaps storage reads with recomputation during session restoration~\cite{llmasys}. MNN-LLM also uses flash storage for embedding weights and portions of the KV cache~\cite{mnnllm}. TTFT can vary across cold starts, restored sessions with resident weights, and uninterrupted sessions.

On single-board computers, LLMPi evaluates different quantization schemes on the Raspberry Pi~5~\cite{pi}. Nguyen and Nguyen compare LLM inference across Raspberry Pi and Orange Pi boards and further examine the effects of runtime selection and CPU core allocation on the Orange Pi~5 Pro~\cite{sbc}. On a microcontroller, Deeploy maps a small language model to RISC-V cores and an NPU~\cite{deeploy}.

\subsection{Socket locality and cache residency}

\parlabel{NUMA-aware execution.}
On multisocket CPU servers, accessing memory on a remote NUMA node typically incurs higher latency than accessing local memory. A server can assign independent requests to workers pinned to individual NUMA nodes~\cite{cpuaccel}. Maintaining local model replicas reduces remote memory accesses at the cost of additional memory. Alternatively, distributing a single request across CPU sockets can reduce decoding latency but introduces communication and synchronization overheads~\cite{cpuopt,distcpu}. ArcLight coordinates thread scheduling, memory management, and tensor parallelism to reduce remote memory accesses on many-core processors~\cite{arclight}. Sandwich switches between execution plans for prefill and decoding, accounting for the topology of cores and shared caches within NUMA nodes~\cite{sandwich}.

\parlabel{Cache residency.}
Zhang et al.\ investigate cache-resident inference on CPU clusters with large last-level caches~\cite{llcache}. With an even distribution of layers, increasing pipeline depth reduces the weight footprint per stage but requires more concurrent requests to keep the pipeline occupied. If concurrency grows in proportion to pipeline depth, the KV cache footprint per stage can remain unchanged. The authors separate weight-intensive operators from attention and KV cache management across CPU sockets to reduce cache contention. The benefits depend on cache pressure and the coordination overhead between sockets.

\subsection{Offloading between CPUs and GPUs}

\parlabel{Weight offloading.}
For discrete GPUs, the bandwidth of the CPU--GPU interconnect can limit inference performance. DeepSpeed's ZeRO-Inference stores model weights in host memory or NVMe storage and transfers them to the GPU layer by layer~\cite{deepspeed}. FlexGen searches for tensor placements and execution schedules across GPU, CPU, and disk to maximize inference throughput~\cite{flexgen}. Processing multiple requests while a layer remains resident amortizes the cost of transferring its weights, although single-stream decoding offers limited opportunities for such reuse.

\parlabel{CPU--GPU cooperative execution.}
Offloading can also extend to computation. FlexInfer uses a performance estimator to select an execution policy for each inference phase~\cite{flexinfer}. HeteGen overlaps CPU computation with weight transfers to mitigate I/O bottlenecks~\cite{hetgen}. LIA combines GPU computation with AMX-enabled CPU execution and offloading to Compute Express Link (CXL) memory~\cite{lia}. Opportunities for overlap depend on data dependencies and available memory. For example, a runtime can prefetch the next layer's weights while the current layer executes, whereas the next layer must wait for its input activations~\cite{deepspeed,flexgen}.

\parlabel{Attention offloading.}
Computing attention on the CPU can avoid repeated transfers of the KV cache to the GPU. FastDecode distributes attention computation and KV caching across multiple CPU nodes. At each decoding step, the GPU sends the current query and new KV entries to CPU workers and receives the attention output~\cite{fastdecode}. NEO offloads decoding attention and the KV cache of selected requests to the local CPU and uses load-aware scheduling to balance CPU and GPU workloads~\cite{neo}.

\subsection{Sparse activation and expert placement}

\parlabel{Activation-aware placement.}
For models exhibiting activation sparsity, the frequency with which neurons are activated can guide their placement. PowerInfer assigns frequently activated neurons to the GPU and processes less frequently activated neurons on the CPU~\cite{powerinfer}. On smartphones, PowerInfer-2 distributes neuron clusters between the CPU and NPU during decoding and overlaps computation with weight loading from flash storage~\cite{powerinfer2}.

\parlabel{Expert placement and caching.}
In a mixture-of-experts (MoE) layer with top-$k$ routing, the router selects $k$ experts for each token. Larger batches can amortize the cost of transferring expert weights~\cite{moelight} while increasing the number of distinct experts accessed~\cite{deepmoe}. For experts residing in host memory, Fiddler uses the number of assigned tokens to determine whether to execute them on the CPU or transfer their weights to the GPU~\cite{fiddler}. KTransformers combines AMX-optimized CPU kernels with asynchronous CPU--GPU scheduling~\cite{kt}, while MoE-Lightning overlaps CPU and GPU computation with paged weight transfers during batched decoding~\cite{moelight}. Expert activation patterns can also guide caching and prefetching. MoE-Infinity uses historical activation traces to predict which experts will be needed~\cite{moeinfty}. FlashMoE employs a learned cache replacement policy that combines access recency and frequency to reduce SSD reads~\cite{flashmoe}.

\parlabel{Expert parallelism.}
In multi-GPU systems, expert parallelism distributes experts across GPUs and routes tokens to the devices hosting their selected experts. DeepSpeed-MoE uses hierarchical all-to-all communication within and across nodes to coordinate this exchange~\cite{deepmoe}. Uneven token assignments can cause lightly loaded GPUs to wait for more heavily loaded GPUs, increasing inference latency~\cite{straggler}.

\subsection{Parallelism across GPUs and edge devices}

\parlabel{GPU parallelism.}
Tensor parallelism distributes the computation within a layer across GPUs. In Megatron-LM's feed-forward block, each GPU computes a subset of the intermediate features, and an all-reduce combines the partial outputs of the second projection~\cite{megatronlm}. During decoding with small batches, communication latency can dominate the cost of these reductions~\cite{nvrar}. Pipeline parallelism assigns successive groups of layers to different GPUs. Pipeline stages can process different microbatches concurrently, although variations in microbatch execution time can leave GPUs idle~\cite{sarathi}. In synthetic benchmarks, Singhania et al.\ find that halving the number of input rows nearly halves matrix multiplication time for prefill but produces a smaller reduction for decoding~\cite{nvrar}. For long contexts, LoongServe uses sequence parallelism to distribute tokens across GPUs and dynamically adjusts the degree of parallelism across inference phases while reducing KV cache migration overhead~\cite{loongserve}.

\parlabel{Distributed inference across edge devices.}
Differences in computational capacity, available memory, and network bandwidth influence how models are partitioned across edge devices. LinguaLinked balances workloads across mobile devices~\cite{lingua}, whereas EdgeShard jointly optimizes device selection and model partitioning~\cite{edgeshard}. Galaxy overlaps computation with communication at the tile level~\cite{galaxy}, while Prima.cpp overlaps disk I/O with computation on heterogeneous home clusters~\cite{prima}. In decentralized environments, Petals supports recovery by reassigning computation when participating servers become unavailable~\cite{pets}.

\subsection{Batching and phase disaggregation}

\parlabel{Continuous batching and chunked prefill.}
In a fixed batch, completed requests can continue to occupy computational resources until the longest request finishes. Orca schedules requests at iteration boundaries, allowing requests to join or leave the batch as generation proceeds~\cite{orca}. To limit decoding delays caused by new prompts, Sarathi-Serve schedules prefill chunks alongside decoding requests within a per-iteration token budget. A smaller budget can lower inter-token latency but may reduce GPU utilization and increase repeated KV cache accesses~\cite{sarathi}.

\parlabel{Prefill and decoding disaggregation.}
Assigning prefill and decoding to separate resources can reduce interference between the two phases but requires transferring the KV cache between workers. Splitwise assigns each phase to a separate machine and, for larger prompts, overlaps layer-wise KV cache transfers with the computation of subsequent layers~\cite{splitwise}. As in Eq.~\eqref{eq:split}, only the portion of the transfer delay exposed on the critical path contributes to the handoff overhead.

\parlabel{Overlapping KV transfers.}
For an isolated request, hiding a constant fraction $\rho$ of transfer time leaves $\kappa'=(1-\rho)\kappa$. At fixed $G$, phase throughputs, and $H_0$, the saving over the faster single backend is
\begin{equation}
  F(P)=\min\{P\delta_p,D\}-H_0-\kappa'P.
\end{equation}
For $0<\kappa'<\delta_p$, the slope changes from $\delta_p-\kappa'$ to $-\kappa'$ at $P^\star=D/\delta_p$. In this continuous model, greater overlap raises the maximum saving $D(1-\kappa'/\delta_p)-H_0$ without shifting $P^\star$.

In a shared service, the benefits of phase disaggregation also depend on interconnect bandwidth and queueing delays in each resource pool. DistServe jointly optimizes resource allocation and parallelism strategies for each phase to maximize per-GPU goodput under time-to-first-token and time-per-output-token constraints~\cite{distserve}.

\parlabel{Request migration and fairness.}
Scheduling decisions can also change during generation. Llumnix migrates ongoing requests and their KV caches between instances to balance workloads and accommodate different request priorities~\cite{llumnix}. Fairness introduces an additional consideration because serving equal numbers of requests can allocate substantially different amounts of computation to clients with different prompt and output lengths. The Virtual Token Counter (VTC) addresses this issue by using weighted counts of input and output tokens to guide scheduling decisions across clients~\cite{vtc}.

\section{Comparative evidence and evaluation}
\label{sec:evidence}

A scheduler can shorten pauses during generation while delaying the first token. Similarly, a smaller memory footprint can come at the cost of lower throughput. Table~\ref{tab:observed} illustrates these trade-offs through comparisons within individual studies.

\begin{table*}[t]
  \caption{Inference performance across seven studies. Each row compares two configurations within the same experiment. Bold marks higher throughput, lower latency, or lower memory use. Batched throughput is aggregated across requests. TPOT denotes time per output token, RSS denotes resident set size, and P99 gap denotes the 99th percentile of inter-token latency.}
  \vspace{-10pt}
  \label{tab:observed}
  \centering
  \small
  \setlength{\tabcolsep}{2.5pt}
  \renewcommand{\arraystretch}{1.32}

  \newcommand{\rowentry}[2]{%
    \multirow{#1}{*}{#2}}
  \newcommand{\twolines}[3]{%
    \multirow{#1}{*}{\shortstack[l]{#2\\[2pt]#3}}}

  \begin{tabular*}{\textwidth} {@{\extracolsep{\fill}}lllllrr@{}}
    \toprule
    & \multicolumn{2}{c}{\textbf{Configurations}} & \multicolumn{2}{c}{\textbf{Experiment}} & \multicolumn{2}{c}{\textbf{Reported values}} \\
    \cmidrule(lr){2-3}
    \cmidrule(lr){4-5}
    \cmidrule(l){6-7}
    \textbf{Study and setup} & \textbf{Baseline} & \textbf{Alternative} & \textbf{Condition} & \textbf{Metric} & \textbf{Baseline} & \textbf{Alternative} \\
    \midrule

    \twolines{3} {\textbf{Gope et al.}~\cite{armcode}} {Graviton3, Llama-3 8B} & \twolines{3}{llama.cpp}{Q4\_0} & \twolines{3}{Optimized}{Q4\_0\_8\_8} & Batch 1 & Prefill (tok/s) & 190.4 & \textbf{570.9} \\
    & & & Batch 1 & Decode (tok/s) & 46.0 & \textbf{46.8} \\
    & & & Batch 32 & Decode (tok/s) & 166.8 & \textbf{342.9} \\
    \midrule

    \twolines{2} {\textbf{Zhang et al.}~\cite{llcache}} {EPYC 9684X, Llama-3.2-3B} & \rowentry{2}{llama.cpp} & \twolines{2}{Cache-resident}{prototype} & Batch 1 & TPOT (ms) & 48.6 & \textbf{4.2} \\
    & & & Batch 32 & TPOT (ms) & 215.8 & \textbf{76.3} \\
    \midrule

    \twolines{2} {\textbf{Zhang and Huang}~\cite{iphone}} {iPhone 15 Pro, Llama-3.2-1B} & \rowentry{2}{CPU (2 threads)} & \rowentry{2}{GPU enabled} & F16 & Generation (tok/s) & \textbf{17.0} & 12.8 \\
    & & & Q4 & Generation (tok/s) & 29.6 & \textbf{33.5} \\
    \midrule

    \twolines{2} {\textbf{EAGLE}~\cite{eagle}} {RTX 3090, Llama-2-Chat 7B} & \rowentry{2}{gpt-fast} & \rowentry{2}{gpt-fast + EAGLE} & FP16 & Generation (tok/s) & 55.1 & \textbf{100.2} \\
    & & & INT4 & Generation (tok/s) & 106.9 & \textbf{160.4} \\
    \midrule

    \twolines{2} {\textbf{QServe}~\cite{qserve}} {A100, attention kernel} & \twolines{2}{TensorRT-LLM}{KV8} & \rowentry{2}{Optimized KV4} & 512 tokens & Latency (ms) & 0.23 & \textbf{0.16} \\
    & & & 1,024 tokens & Latency (ms) & 0.42 & \textbf{0.28} \\
    \midrule

    \twolines{2} {\textbf{MemVanta}~\cite{memvanta}} {CPU, OpenLLaMA 7B v2} & \rowentry{2}{llama.cpp} & \rowentry{2}{MemVanta} & \twolines{2}{512 tokens in}{128 tokens out} & Peak RSS (GiB) & 7.24 & \textbf{3.80} \\
    & & & & Generation (tok/s) & \textbf{7.76} & 1.52 \\
    \midrule

    \twolines{2} {\textbf{Sarathi-Serve}~\cite{sarathi}} {Two A100s, Yi-34B} & \rowentry{2}{Hybrid batching} & \twolines{2}{Hybrid batching}{with chunking} & \twolines{2}{128 chat}{requests} & Median TTFT (s) & \textbf{0.53} & 0.76 \\
    & & & & P99 gap (s) & 0.68 & \textbf{0.14} \\
    \bottomrule
  \end{tabular*}
  \vspace{-15pt}
  \par\smallskip
  \begin{minipage}{\textwidth}
  \end{minipage}
\end{table*}

\subsection{Latency, throughput, and capacity}

\begingroup
\setlength{\emergencystretch}{1em}

\parlabel{Batch size and weight reuse.}
Gope et al.\ compare two four-bit kernels on 64 Graviton3 cores with 128 input and 128 output tokens per sequence. At batch one, the optimized kernel nearly triples prefill throughput, while decoding remains memory-bound. The reported rates give decoding speedups of $1.02\times$ at batch one and $2.06\times$ at batch 32~\cite{armcode}. Batched decoding allows the kernel to reuse weights across sequences. Zhang et al.\ observe larger relative gains at smaller batch sizes for INT8 Llama-3.2-3B with a 4,096-token context. The speedup of their cache-resident prototype over llama.cpp decreases as the batch size increases. At larger batches, llama.cpp can also spread the cost of loading weights across more sequences. In this experiment, the prototype uses a specialized thread pool and runs weight operations and attention on the same socket~\cite{llcache}.

\parlabel{Throughput and inter-token latency.}
The aggregate rate of 342.9 tokens/s in the Arm experiment corresponds to 2.9\,ms per token across the batch. If all 32 requests advance by one token in each round, the implied mean round time is $32/342.9\approx93$\,ms. Per-request measurements show how inter-token delays vary across users and over the course of a response.

\parlabel{Precision and baseline choice.}
On an ice-cooled iPhone 15 Pro running Llama-3.2-1B with llama.cpp, two CPU threads give higher throughput at F16, while the GPU-enabled backend is faster at Q4~\cite{iphone}. For Llama-2-Chat 7B on MT-Bench at temperature zero, EAGLE speeds up gpt-fast by $1.82\times$ at FP16 and $1.50\times$ at INT4. Among these configurations, gpt-fast with EAGLE at INT4 achieves the highest generation throughput at 160.4 tokens/s~\cite{eagle}.

\parlabel{Handoff thresholds across devices.}
Using the four-bit Llama-3.2-1B rates for llama.cpp from Cai et al.~\cite{npu} as constant inputs to Eq.~\eqref{eq:handoff} with $P=G=256$, we estimate handoff thresholds of 0.44, 0.43, 0.37, and 0.97\,s for the Xiaomi 17, OnePlus 15, Xiaomi 15, and Xiaomi 14, respectively. The first two thresholds are similar, yet prefill savings set the limit on the Xiaomi 17 and decoding savings on the OnePlus 15. Under the constant-throughput model in Section~\ref{sec:placement}, the prompt lengths maximizing the modeled latency saving for $G=256$ are approximately 1,271 tokens on the Xiaomi 17 and 174 tokens on the OnePlus 15, respectively, provided that $0<\kappa'<\delta_p$ on each device. At a prompt length of 256 tokens, the model therefore predicts that a small increase in prompt length increases the latency saving on the Xiaomi 17 and decreases it on the OnePlus 15.

\parlabel{Sensitivity across devices and models.}
Using these measurements~\cite{npu}, we further apply Eq.~\eqref{eq:robust} to all 20 four-bit llama.cpp model--device combinations with CPU and GPU measurements. For $P=G=256$, 19 of the 20 configurations admit a positive nominal handoff threshold. Under hypothetical throughput variations of $\pm 5\%$ and $\pm 10\%$, respectively, 16 and 10 configurations retain a positive worst-case threshold. For Llama-3.2-1B, the Xiaomi 17 and OnePlus 15 have similar nominal thresholds of 439 and 428\,ms, respectively. Under the $\pm 5\%$ uncertainty model, their corresponding worst-case thresholds are 384 and 53\,ms. These results illustrate how the framework can distinguish configurations with similar nominal handoff thresholds but different sensitivity to throughput variations, providing additional guidance for processor selection under changing operating conditions.

\parlabel{From kernels to systems.}
In the QServe study, replacing static per-tensor eight-bit KV quantization with dynamic per-head four-bit quantization initially increases attention latency on the A100. The authors reduce the cost of dequantization, use FP16 arithmetic, and prefetch quantization parameters. With these changes, the four-bit kernel is faster at both context lengths shown in Table~\ref{tab:observed}.

For Llama-2-7B with 1,024 input and 512 output tokens, the authors compare the peak generation rates of QServe and TensorRT-LLM within each GPU's memory budget. The best-performing TensorRT-LLM configuration on both GPUs uses eight-bit weights and activations. QServe retains eight-bit activations and reduces weight precision to four bits, using per-channel quantization on the A100 and groupwise quantization on the L40S. Batch sizes can differ across systems. The reported speedups of $1.25\times$ on the A100 and $1.88\times$ on the L40S therefore describe the complete systems~\cite{qserve}.

\parlabel{Memory use and capacity.}
MemVanta and llama.cpp run the same OpenLLaMA 7B v2 Q4\_0 model file on four CPU threads. MemVanta reduces peak resident memory by 47.5\% and achieves approximately one fifth of the generation throughput of llama.cpp. Peak resident set size measures the maximum amount of physical memory occupied by a process during execution. The authors further investigate the memory requirements of both runtimes through a separate experiment in which they vary the memory limit with swap disabled and examine whether each runtime completes inference on a shorter workload~\cite{memvanta}.

In a shared service, memory savings can allow more requests to run concurrently. For OPT-13B on a 40\,GB A100, vLLM averages 30.42 requests per batch on a ShareGPT-based trace at two requests per second. The authors' reimplementation of Orca with known output lengths averages 13.62~\cite{paged}. These counts measure batch occupancy.

\parlabel{First-token and streaming latency.}
In the Sarathi-Serve chat experiment with a 1,024-token budget, adding chunked prefill to hybrid batching raises median TTFT by 230\,ms but reduces the 99th-percentile token gap by 540\,ms. Compared with chunking alone, the combined policy improves both metrics~\cite{sarathi}. The choice between hybrid batching alone and the combined policy depends on whether the application prioritizes a quick first token or shorter pauses during generation.

\par\endgroup

\subsection{Energy efficiency and output quality}

\begingroup
\setlength{\emergencystretch}{1em}

\parlabel{Power consumption and energy efficiency.}
Lower power consumption does not necessarily imply lower energy consumption per token. When measured over the same interval, energy per generated token equals average power divided by generation throughput.

The T-MAC study illustrates this distinction using a two-bit Llama-2-7B model on an NVIDIA Jetson AGX Orin~\cite{tmac}. With llama.cpp, CPU execution draws less power than GPU execution (15.0 versus 30.8\,W), but the higher throughput of the GPU reduces energy consumption from 2.12 to 1.54\,J per token. The authors report an energy consumption of 0.66\,J per token for T-MAC on the CPU. Among these configurations, GPU execution achieves the highest throughput, whereas T-MAC on the CPU achieves the lowest energy consumption per token.

\parlabel{Energy measurement.}
Energy comparisons depend on which components are measured and how idle power is accounted for. MLPerf Power emphasizes system-level power measurement~\cite{mlperfpower}, whereas the ML.ENERGY benchmark focuses on GPU energy consumption under realistic inference workloads~\cite{mllmbench}. On systems with discrete GPUs, measuring only GPU board power excludes the energy consumed by the host CPU and system memory. This distinction is particularly relevant when attention or expert computation is offloaded to the CPU.

Edge studies examine inference latency and throughput on single-board computers~\cite{edgearch} and compare the energy efficiency of CPU-only and GPU-accelerated inference on Jetson devices~\cite{edgebench,edgefoot}. Husom et al.\ use the measured idle power of a Raspberry Pi~4 to subtract the corresponding baseline energy from their inference measurements~\cite{sustain}. During sustained inference, thermal throttling can reduce decoding throughput over successive requests, making experiment duration an important consideration~\cite{sustained}.

\parlabel{Workload and output quality.}
The energy required to complete a task depends on both the workload and the model used to perform it~\cite{powerhungry}. A lower energy cost per token may still result in higher energy consumption per task if the model generates longer responses or requires multiple attempts. MLPerf Mobile addresses workload comparability by specifying benchmark tasks and minimum quality requirements~\cite{mlperfmob}.

Different experimental configurations can illuminate complementary aspects of an inference method. For example, Zhang et al.\ measure the latency and throughput of NoMAD-Attention with CodeLlama-7B on a CPU and evaluate accuracy and perplexity with four LLaMA and LLaMA-2 models on GPUs~\cite{nomad}. For a specific deployment, measuring latency and quality together on the intended model and hardware helps determine which configurations meet both application targets.
\par\endgroup

\section{Open research directions}
\label{sec:directions}

\parlabel{Predicting a change in the preferred backend.}
On a phone, the faster backend can vary with the inference phase~\cite{npu} and, even under controlled thermal conditions, with numerical precision~\cite{iphone}. Before prefill, how reliably can a scheduler predict whether switching processors between phases will reduce latency when the response length is unknown? A scheduler could use Eq.~\eqref{eq:handoff} to estimate the benefit of switching processors and Eq.~\eqref{eq:new} to assess how sensitive that decision is to uncertainty in response length. Future work could investigate how these estimates generalize across devices and applications as decoding throughput varies with context length and temperature.

\parlabel{Keeping state between intermittent requests.}
A sensor assistant can retain the KV state of an instruction prefix in device memory~\cite{sglang}, store it in host memory~\cite{cacheblend}, or recompute it on demand~\cite{llmasys}. How should a runtime choose which prefixes to retain when requests share KV blocks? For an independent prefix, a scheduler could estimate time saved per byte by multiplying expected hits over a fixed interval by the savings per hit and dividing by the resident size. With shared prefixes, evicting a leaf may free little memory, whereas evicting a subtree may affect several users. Future work could predict the additional latency across requests per byte freed in each memory tier.

\parlabel{Deciding when to speculate.}
GPU verification costs vary with batch size and context length~\cite{magicdec}, while CPU overheads include context switching, graph reconstruction, and KV rollback~\cite{speccpu}. TurboSpec adapts speculation to changing workloads~\cite{turbospec}, and Cadence limits per-request delays from speculation~\cite{cadence}. Future work could extend Eq.~\eqref{eq:spec} to guide draft length selection based on context lengths and latency requirements, improving throughput while limiting delays for short commands served alongside long-context requests.

\parlabel{Routing prompts across GPU workers.}
Preble balances prefix reuse against computational load~\cite{preble}, while Mooncake uses prefix matches and queueing delays to predict TTFT~\cite{mooncake}. How can a router reduce TTFT for new requests while limiting delays to ongoing streams? One approach is to predict how prefill computation and KV transfers affect inter-token latency for requests sharing a GPU or network link. Future work could use these predictions to guide routing as prefix sharing, network contention, and request concurrency change.

\section{Conclusion}

We investigated the principles underlying efficient language model inference on CPUs, GPUs, and heterogeneous systems, from mobile devices to large-scale inference services. Our analysis establishes a handoff threshold below which switching processors between prefill and decoding reduces request latency. For a fixed output length, short prompts may yield insufficient prefill savings to cover setup costs, while long prompts can incur KV transfer delays that exceed the decoding savings. Across 20 model--device configurations, we found that similar nominal handoff thresholds can correspond to substantially different sensitivities to throughput uncertainty. We also bounded the additional latency due to output length prediction errors and identified conditions under which the selected strategy remains optimal. For a given prediction error, the bound decreases as the difference in per-token decoding time between processors narrows.

The relative performance of CPUs and GPUs depends on the inference phase and numerical precision, while context length and batch size shape the benefits of individual optimizations. Memory savings can require additional computation, and higher aggregate throughput can increase latency for individual users. Memory constraints, communication overheads, and scheduling delays further influence how kernel-level improvements translate into end-to-end performance. These trade-offs highlight the importance of evaluating latency, throughput, and energy efficiency under representative workloads and comparable output quality.

\section{Disclosure of AI use}

We used ChatGPT to assist with methodological refinement, data analysis, consistency checks, and language editing. The authors reviewed and revised the AI-assisted material and take full responsibility for the contents of this paper.

\par\endgroup

\bibliographystyle{ACM-Reference-Format}
\bibliography{references}
\balance
\end{document}